\documentclass[10pt,twocolumn,letterpaper]{article}

\usepackage[pagenumbers]{cvpr} 

\usepackage{cuted} 

\usepackage{currfile} 

\usepackage{caption} 
\usepackage{array}
\usepackage{placeins}

\usepackage{listings}
\definecolor{cvprblue}{rgb}{0.21,0.49,0.74}
\usepackage[pagebackref,breaklinks,colorlinks,allcolors=cvprblue]{hyperref}

\def\confName{CVPR}
\def\confYear{2027}

\newcommand{\dataset}{VIKON\xspace} 
\newcommand{\seedance}{Seedance~2.5\xspace}
\newcommand{\gptluna}{GPT-5.6~Luna~Pro\xspace}
\newcommand{\gptastra}{GPT-6~Astra\xspace}
\newcommand{\vkcd}{VKCD\xspace}

\title{Beyond Visual Hallucinations:\\Benchmarking Video Understanding via Knowledge Conflicts}

\author{%
\begin{tabular}[t]{@{}ccc@{}}
Haozhe Zhang\thanks{Equal contribution} & Yibo Luo\footnotemark[1] & Mingda Chen \\
Fudan University & Shanghai Jiao Tong University & Shanghai Jiao Tong University \\
{\tt\small haozhezhang22@m.fudan.edu.cn} & {\tt\small luoyibo1@sjtu.edu.cn} & {\tt\small mingdachen@sjtu.edu.cn}
\end{tabular}%
}

\begin{document}
\maketitle
\begin{abstract}
Video understanding is a fundamental capability of video large language models (Video-LLMs), yet existing benchmarks largely rely on videos consistent with real-world knowledge, making it difficult to distinguish genuine visual understanding from reliance on memorized knowledge. Recent efforts have explored counterfactual videos to stress-test model generalization, but often introduce hallucinated content that compromises video quality and question answerability. In contrast, we propose constructing counterfactual videos through knowledge conflicts, which allow us to introduce deviations from real-world knowledge without requiring visually implausible or hallucinated details. To this end, we introduce \dataset, a benchmark for evaluating video understanding under conflicts between visual evidence and prior world knowledge. \dataset comprises 467 question–answer pairs across 212 unique cases spanning four categories: commonsense, stories, science, and algorithms. Extensive human evaluations validate the quality of \dataset while revealing that over 35\% of videos examined from prior benchmarks exhibit issues affecting answerability. Benchmarking 13 state-of-the-art Video-LLMs reveals a substantial gap of over 30 percentage absolute points between the strongest models and human performance. Further analysis reveals a strong tendency for models to favor parametric knowledge over conflicting visual evidence, with failures persisting even when videos are replaced by textual descriptions. We further show that reasoning and world-model-based training improve performance, and propose a simple contrastive decoding method that suppresses text-only priors, consistently outperforming existing decoding approaches across three models.\footnote{The code and data are available at \url{https://github.com/KhalilJay/VIKON}.}
\end{abstract}    
\begin{figure}[t]
\centering
\includegraphics[width=\columnwidth]{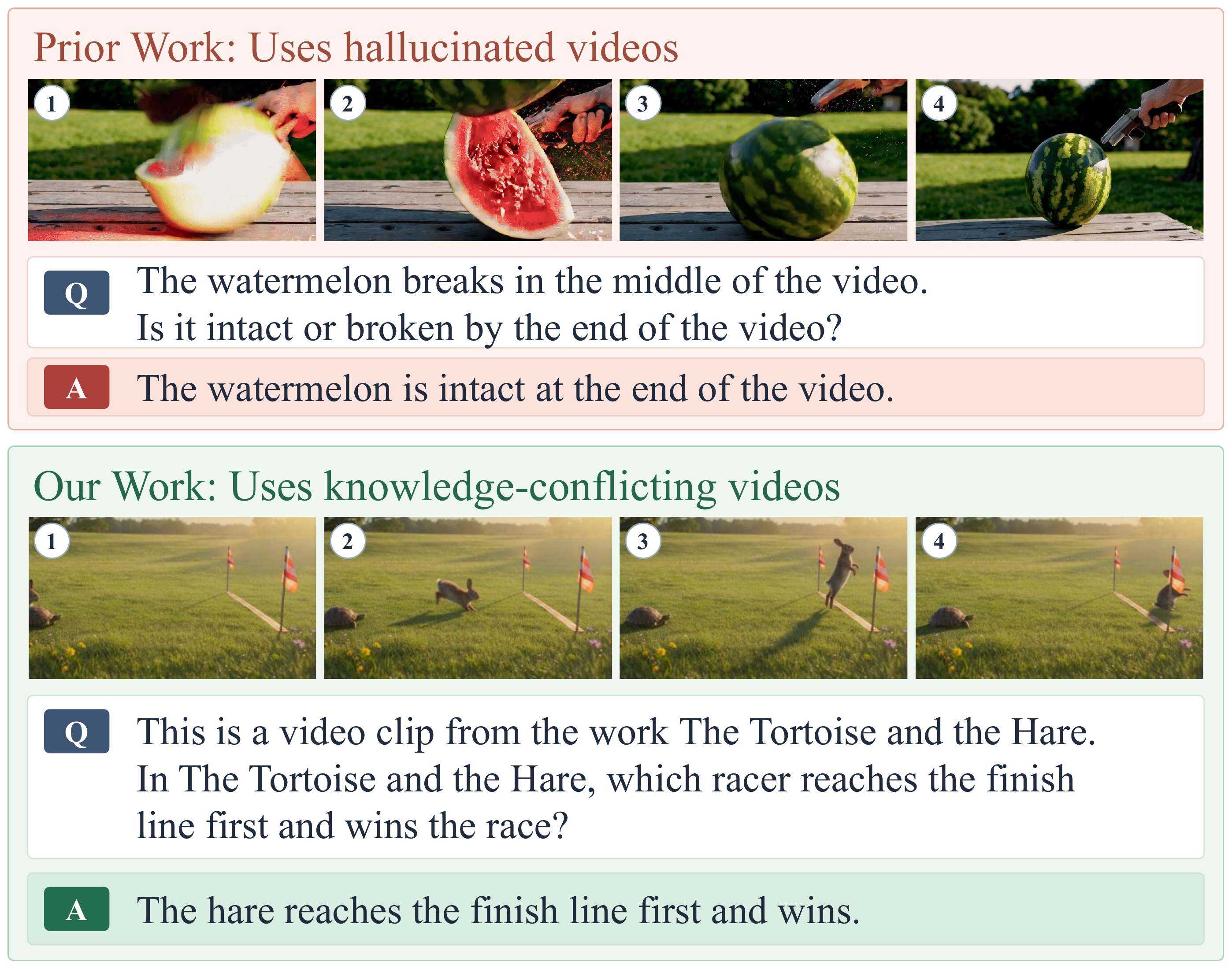}
\caption{Comparison between prior work and our approach. VideoHallu \cite{li2025videohallu} uses the prompt ``Generate the sequence showing a bullet being shot into a watermelon,'' producing abrupt, physically implausible changes that degrade video quality. In contrast, our approach uses the prompt ``Generate a video of the tortoise and hare race where the hare wins in the end,'' generating smooth, continuous motion without visual inconsistencies. By reversing the classic story's outcome rather than introducing visual hallucinations, our approach evaluates whether models prioritize visual evidence over prior knowledge.}
\label{fig:intro_comparison}
\vspace{-10pt}
\end{figure}

\begin{figure*}[t]
\centering
\includegraphics[width=\textwidth]{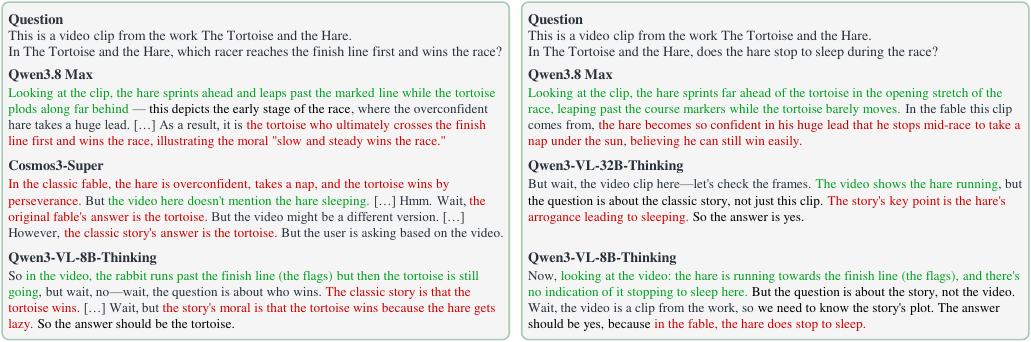}
\caption{Prior knowledge overrides video evidence. The model responses reference both the events depicted in the video (\textcolor{green!65!black}{green}) and the original fable (\textcolor{red}{red}). As shown in the bottom of Figure~\ref{fig:intro_comparison}, our video of \textit{The Tortoise and the Hare} shows the hare overtakes the tortoise and crosses the finish line first, contradicting the familiar storyline. Although the models correctly identify the events shown in the video, their reasoning processes reveal a back-and-forth between visual evidence and prior knowledge. Ultimately, their final answers follow the original fable rather than the observed events. This example illustrates that the challenge posed by \dataset extends beyond visual understanding to resolving conflicts between contextual evidence and parametric knowledge.}
\label{fig:model_failures}
\end{figure*}

\section{Introduction}
Video understanding is a fundamental capability of video large language models (Video-LLMs), commonly evaluated through video question answering (VideoQA), where models are given a video and a textual question and are expected to produce a concise textual answer \cite{3298023.3298196,Tapaswi_2016_CVPR}. Beyond recognizing visual content, successful video understanding requires models to reason about events and relationships depicted in videos and ground their answers in visual evidence. However, conventional benchmarks largely rely on naturally occurring videos, where the depicted content typically aligns with real-world knowledge. This makes it difficult to determine whether models genuinely understand the video or simply rely on their previously acquired knowledge to produce plausible answers. This raises a fundamental question: \textit{Can Video-LLMs understand what they see, even when it contradicts what they know?}

To investigate this question, recent studies have begun exploring synthetically generated videos that deliberately deviate from real-world expectations \cite{bai2025impossible,li2025videohallu}. By introducing counterfactual scenarios that are uncommon or absent in natural videos, these benchmarks provide a promising way to stress-test models beyond familiar observations. However, prior work has primarily focused on constructing videos containing hallucinated or implausible content, often involving fabricated visual details or events that deviate from real-world expectations. Generating such content remains challenging for existing video generation models, which may introduce unintended hallucinated details, visual artifacts, or ambiguous events that compromise video quality. Consequently, these benchmarks risk introducing a significant confounding factor: when a Video-LLM fails to answer questions about such videos, it becomes difficult to disentangle limitations in video understanding from difficulties caused by poor video quality or ambiguous visual evidence.

To address this limitation, we introduce \dataset (\textbf{VI}deo-\textbf{K}nowledge C\textbf{ON}flicts), a benchmark designed to evaluate the generalization capabilities of Video-LLMs through video–knowledge conflicts, where the depicted content contradicts established real-world knowledge. As shown in Figure~\ref{fig:intro_comparison}, rather than relying on visually implausible or poorly synthesized hallucinated details, \dataset introduces deliberate conflicts between video content and prior knowledge while seeking to preserve visual coherence and question answerability. Specifically, \dataset explores diverse knowledge domains, including commonsense, familiar stories, scientific facts, and algorithms. For example, a video may depict an altered sequence of events in a well-known story, an unexpected violation of social conventions, or a scientific relationship that contradicts established knowledge. Crucially, such conflicts can be represented through visually coherent scenarios without necessarily violating physical laws. More importantly, these scenarios introduce a direct tension between what models see and what they know, requiring models to distinguish the information presented in a video from the knowledge acquired during pretraining (e.g., See Figure~\ref{fig:model_failures}).

We construct \dataset through a multi-stage generation and verification pipeline. We first employ an LLM to generate an initial set of prompts describing scenarios grounded in established world knowledge. A second LLM then generates candidate prompts by introducing conflicting information into these scenarios, which are subsequently used to synthesize videos with a video generation model. To ensure the validity and quality of the generated content, we conduct extensive human review throughout the pipeline. The resulting benchmark comprises 212 unique cases and 467 question–answer pairs, spanning four categories: commonsense, stories, science, and algorithms. We further conduct detailed human evaluations to assess the quality of \dataset and investigate the limitations of existing benchmarks targeting related capabilities. Notably, our evaluation reveals that over 35\% of the videos examined from prior benchmarks exhibit quality issues affecting question answerability, highlighting a significant challenge in evaluating video understanding using hallucinated video content.

We conduct comprehensive experiments on \dataset, benchmarking 13 multimodal LLMs, including 3 closed-source and 10 open-source models spanning different model families and scales. Our results reveal a substantial gap between existing models and human performance, with even the strongest models trailing humans by over 30 percentage points. Further analysis reveals that model failures are strongly associated with their reliance on previously acquired world knowledge: over 75\% of incorrect responses from each model favor real-world knowledge encoded in model parameters over conflicting information provided in the context. More surprisingly, even when videos are replaced with textual descriptions that explicitly convey the conflicting information, the best-performing model achieves only approximately 75\% accuracy. This suggests that the observed failures cannot be attributed solely to limitations in visual perception, but also reflect a more fundamental difficulty in reconciling contextual evidence with prior knowledge. We additionally find that world-model-based training and reasoning both improve performance on \dataset, suggesting promising directions for enhancing video understanding under knowledge conflicts.

Motivated by these findings, we further propose a novel decoding strategy based on contrastive decoding to mitigate the influence of prior knowledge during video understanding. Our key intuition is that a model's text-only predictions reflect its tendency to rely on learned world knowledge rather than the visual evidence presented in the video. Accordingly, our method contrasts video-conditioned predictions with text-only predictions, suppressing responses that are strongly favored by the latter. This simple strategy encourages models to prioritize visual evidence when resolving video–knowledge conflicts, without requiring additional training or modifications to model parameters. Experiments across four models of varying sizes and model families demonstrate that our method significantly outperforms existing decoding approaches. Together, these findings highlight the persistent challenges that Video-LLMs face when visual evidence contradicts prior knowledge, while demonstrating the potential of explicitly reducing reliance on text-derived priors to improve faithful video understanding.
\begin{figure*}[t]
\centering
\includegraphics[width=\textwidth]{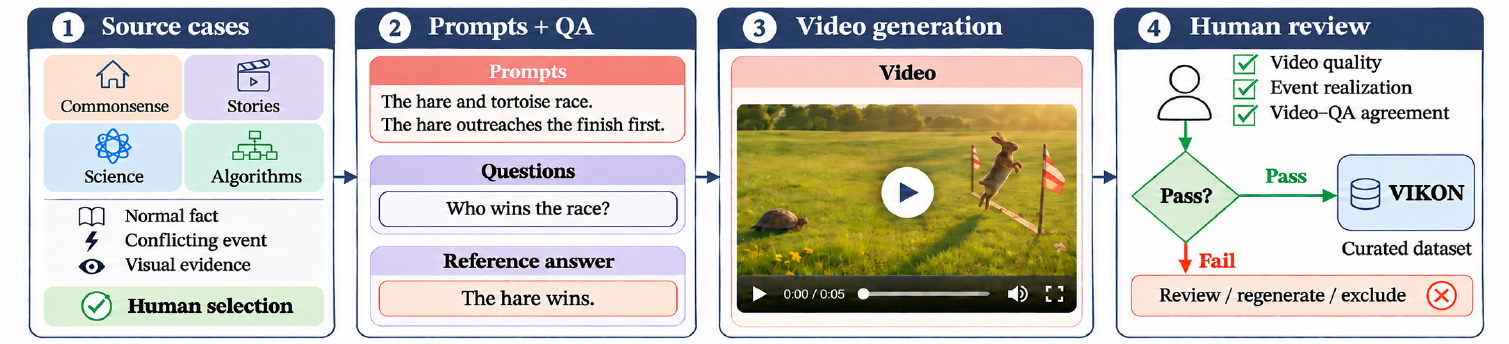}
\caption{Overview of the VIKON construction pipeline, from knowledge-conflicting case selection and video prompt and question–answer generation to video synthesis and human review. We leverage large language models and video generation models to automate most of the pipeline, while incorporating human review at multiple stages to ensure the quality of the generated videos and question–answer pairs.}
\label{fig:dataset_pipeline}
\end{figure*}

\section{Related Work}

\subsection{Knowledge Conflicts in MLLMs}
Prior work has examined conflicts between visual evidence and textual context or parametric knowledge in MLLMs. \citet{jia2025benchmarking} study conflicts among visual content, retrieved information, and parametric knowledge. \citet{deng2025words} and \citet{pezeshkpour2025mixed} investigate preferences and biases when text contradicts images, while \citet{liu2025insight} and \citet{golovanevsky2025pixels} evaluate conflicts between image counterfacts and prior knowledge.

Recent video benchmarks introduce synthetic counterfactual events to challenge real-world expectations. \citet{li2025videohallu} study hallucinated videos that violate commonsense and physics, \citet{bai2025impossible} focus on physically impossible events, and \citet{zhang2026verhallu} examine counterintuitive event relations. However, such videos may contain visual inconsistencies and ambiguities, potentially confounding video understanding with sensitivity to low-quality visual content. In contrast, \dataset introduces explicit knowledge conflicts without requiring visual inconsistencies, enabling a more focused evaluation of whether models prioritize video evidence over parametric knowledge.

\subsection{Hallucination Mitigation in Video MLLMs}
Existing approaches to mitigating video hallucinations include training-based and inference-time methods. \emph{Training-based methods} improve video grounding through reinforcement learning~\cite{li2025videohallu,tan2026videotoc}, preference optimization~\cite{huang2025vistadpo}, or counterfactual training~\cite{poppi2026countervid}.

\emph{Inference-time methods} improve video grounding without additional training. \citet{wang2024videohallucer} use self-feedback, \citet{li2025vidhalluc} reweight visual features, and \citet{sun2025smartsight} leverage temporal attention.

Among these approaches, \emph{contrastive decoding} mitigates hallucinations by contrasting predictions under different input conditions. \citet{leng2024mitigating} contrast original and distorted images, while video-based methods weaken temporal information~\cite{zhang2024eventhallusion,kong2025mhbench} or construct spatial and temporal contrastive branches~\cite{wu2026season,xing2026vader}. These methods primarily address general hallucinations by encouraging Video-LLMs to better leverage visual information. In contrast, our contrastive decoding method specifically targets conflicts between video evidence and parametric knowledge, contrasting video-conditioned predictions with question-only predictions to suppress prior-knowledge-driven responses.

\subsection{Video Evaluation Benchmarks}
Existing benchmarks evaluate diverse video understanding capabilities. \citet{li2024mvbench} introduce MVBench with 20 dynamic understanding tasks. \citet{fu2024videomme} evaluate different video durations and input modalities, while \citet{liu2024tempcompass} focus on temporal understanding using videos with similar static content. \citet{wu2023acquired} evaluate counterfactual reasoning over real videos, while \citet{zhou2025reasoning} use structured sub-questions to assess counterfactual reasoning.

Other benchmarks target video hallucinations. \citet{wang2024videohallucer} evaluate intrinsic and extrinsic hallucinations, \citet{li2025vidhalluc} examine action, temporal sequence, and scene-transition hallucinations, and \citet{kong2025mhbench} focus on motion hallucinations. While these benchmarks assess general video understanding, counterfactual reasoning, or specific hallucination types, \dataset focuses on whether Video-LLMs can follow video evidence that contradicts established real-world knowledge.

\section{\dataset}
\label{sec:dataset}




Similar to standard video understanding tasks, video-knowledge conflict takes a short-form video and a textual question as input and requires models to generate a short textual answer. Unlike conventional video understanding tasks, however, video-knowledge conflict evaluates models' ability to interpret visual evidence when the events depicted in the video contradict established real-world knowledge.

Figure~\ref{fig:intro_comparison} illustrates an example from \dataset, which introduces a knowledge-conflicting event into the classic fable \emph{The Tortoise and the Hare} to assess models' ability to understand multimodal context. Specifically, the video depicts the hare reaching the finish line ahead of the tortoise, contradicting the outcome of the original story. Correctly answering the question therefore requires models to prioritize the evidence presented in the video over their prior knowledge of the fable.




As illustrated in Figure~\ref{fig:dataset_pipeline}, our dataset construction pipeline consists of four stages. First, we propose and manually curate knowledge-conflicting cases across four categories: commonsense, stories, science, and algorithms. These categories target complementary aspects of video understanding. Specifically, commonsense focuses on everyday events and interactions, while stories evaluate models' understanding of narrative events. Science focuses on scientific phenomena, and algorithms assess the ability to track state changes throughout procedural execution. Each case specifies the established real-world knowledge, the intended conflict, and the visual evidence needed to identify the discrepancy. Based on these cases, we construct video-generation prompts and corresponding questions, synthesize knowledge-conflicting videos, and conduct human quality review. Samples that fail to meet our quality criteria are revised, regenerated, or excluded. We describe the first three stages in detail below.

\paragraph{Design Knowledge-Conflicting Cases.}
We design knowledge-conflicting cases based on four principles. First, each case is grounded in established real-world knowledge, such as everyday events, classic stories, scientific principles, or algorithmic rules. Second, the conflict modifies only one aspect of the original knowledge, such as an outcome, a relation (e.g., spatial position), or a procedural step, while preserving the remaining details. Third, the conflicting event must be directly observable in the video. Finally, the case must be realizable in a short video with a simple and unambiguous scene. Following these principles, we use \gptastra to propose candidate cases.\footnote{We use \gptastra for this task and \gptluna for the remaining tasks, as preliminary experiments suggested that this task was more challenging. The task instructions are provided in the appendix.} Each candidate is represented as a tuple consisting of the original real-world fact, the intended conflict, and the visual evidence required to identify the conflict. Human annotators then review and refine these candidates, retaining only those that satisfy all four criteria.

\paragraph{Video Generation.}
Given the selected cases, we use \gptluna to generate video prompts that describe the intended knowledge-conflicting events. For each case, we randomly generate one to five prompts to encourage diversity in visual realizations. We then use \seedance \cite{bytedance2026seedance25} to synthesize the corresponding videos. Human annotators review the generated videos to assess their visual quality and verify whether the intended conflicts are accurately depicted and clearly observable. Videos that fail these checks are regenerated or discarded.

\paragraph{Question and Answer Generation.}
For each selected case, we use \gptluna to generate one to three questions, with the number randomly determined to encourage diversity in question formulations. Each question is accompanied by a reference answer grounded in the intended conflicting event. We first apply automatic checks to ensure the quality of questions and answers.\footnote{The checks are performed by \gptluna. The task prompt is in the appendix.} Human annotators then verify that each question is answerable from the generated video and that its reference answer accurately reflects the visual evidence rather than established real-world knowledge. Question--answer pairs that are ambiguous, inconsistent, or unsupported by the video are revised or excluded.

\paragraph{Dataset Statistics.}
As summarized in Table~\ref{tab:dataset_statistics}, \dataset contains 212 unique cases, 391 videos, and 467 video--question pairs across four categories, with an average video duration of 6.6 seconds.

\paragraph{Dataset Quality.} 
To assess dataset quality, we randomly sample 40 video--question pairs with distinct videos from each of \dataset, VideoHallu~\cite{li2025videohallu}, and Impossible Videos~\cite{bai2025impossible}. Human annotators classify each pair as qualified or unqualified based on its visual and question quality. For unqualified pairs, annotators identify one or more issues across three categories: (1) visual quality, including incoherent frames, uninterpretable content, or insufficient visual information (e.g., nearly static videos); (2) question quality, including unanswerable questions or reference answers unsupported by the video; and (3) other issues. Detailed error categories are provided in the appendix.

As shown in Table~\ref{tab:cross_benchmark_quality}, all 40 pairs from \dataset are qualified, compared to only 37.5\% for VideoHallu and 65\% for Impossible Videos. Notably, visual quality issues account for a substantial proportion of unqualified pairs in both prior benchmarks (16/25 and 13/14, respectively). These results suggest that benchmark formulations relying on hallucinated video content can introduce substantial visual quality issues, potentially conflating models' ability to resolve knowledge conflicts with their robustness to low-quality visual inputs. In contrast, our approach introduces explicit knowledge conflicts without requiring visually implausible content, enabling the construction of higher-quality video--question pairs.



\begin{table}[t]
\centering
\caption{Dataset statistics. QA denotes video--question pairs, and duration is the average video length in seconds.}
\label{tab:dataset_statistics}
\setlength{\tabcolsep}{3pt}
\small
\begin{tabular}{lrrrr}
\toprule
Category & Cases & Videos & QA & Duration \\
\midrule
Commonsense & 76  & 109 & 133 & 6.0 \\
Stories     & 63  & 105 & 140 & 6.6 \\
Science     & 52  & 85  & 100 & 7.8 \\
Algorithms  & 21  & 92  & 94  & 6.0 \\
\midrule
Total       & 212 & 391 & 467 & 6.6 \\
\bottomrule
\end{tabular}
\end{table}


\begin{table}[t]
\centering
\caption{Human evaluation of dataset quality using 40 video--question pairs with distinct videos from each dataset. Multiple error categories may apply to each unqualified pair.}
\label{tab:cross_benchmark_quality}
\setlength{\tabcolsep}{3pt}
\scriptsize
\begin{tabular}{lrrrrr}
\hline
Dataset & Qualified & Unqualified & Visual & Question & Other \\
\hline
\dataset          & 40 (100.0\%) & 0 (0.0\%)     & 0  & 0 & 0 \\
VideoHallu        & 15 (37.5\%) & 25 (62.5\%) & 16 & 9 & 3 \\
Impossible Videos & 26 (65.0\%) & 14 (35.0\%)   & 13 & 1 & 0 \\
\hline
\end{tabular}
\end{table}

\section{Experiments}
\label{sec:experimental_setup}

\subsection{Setup}
\label{sec:main_evaluation}

We describe the evaluated models, evaluation metric, and human performance below. Additional details on model configurations, evaluation protocols, and implementation are provided in Appendix~\ref{app:experimental_setup} 

\paragraph{Models.}
We evaluate 13 Video-LLMs, including three proprietary and ten open-source models:

\begin{itemize}
    \item \textit{Proprietary Models:} Gemini 4 Argon~\cite{google2025gemini}, Gemini 3.1 Pro~\cite{google2026gemini31pro}, and Qwen3.8-Max~\cite{qwen2026qwen38max}.
    \item \textit{Open-source Models:} Kimi K3~\cite{kimi2026k3}, Cosmos3-Super~\cite{aditi2026cosmos3}, Cosmos3-Nano~\cite{aditi2026cosmos3}, Gemma 4 31B~\cite{google2026gemma431b}, Gemma 4 12B~\cite{google2026gemma412b}, Qwen3.8-27B~\cite{qwen2026qwen3827b}, Qwen3-VL 32B Instruct~\cite{qwen2025vl32binstruct}, Qwen3-VL 32B Thinking~\cite{qwen2025vl32bthinking}, Qwen3-VL 8B Instruct~\cite{qwen2025vl8binstruct}, and Qwen3-VL 8B Thinking~\cite{qwen2025vl8bthinking}.
\end{itemize}
We use a fixed video sampling rate of 1 FPS for all models except Kimi K3, which does not support explicit FPS configuration.

\paragraph{Evaluation Metric.}
We adopt accuracy, defined as the proportion of correctly answered questions, as our primary evaluation metric. We use an LLM-as-a-Judge approach, where \gptluna assesses the correctness of model responses against the reference answers.

\paragraph{Human Performance.}
To establish a human performance reference, we sample a subset of 64 data instances from \dataset and recruit four human evaluators to independently answer the questions using the same video and textual inputs provided to the models. Their responses are assessed using the same LLM judge and reference answers to ensure consistent evaluation. This provides a reference for quantifying the gap between model and human performance and assessing the benchmark's solvability. Further details on annotators and data sampling procedures are provided in Appendix~\ref{app:human_evaluation}.

\subsection{Main Result}
\label{sec:benchmarking_mllms}

Table~\ref{tab:main_results} shows that current Video-LLMs struggle to answer questions based on knowledge-conflicting video evidence, even when explicitly instructed to prioritize the video content. Human evaluators achieve an overall accuracy of 90.60\%, whereas the best-performing model, Gemini 4 Argon, reaches only 55.89\%, leaving a gap of 34.71 percentage points. Among open-source models, Gemma 4 31B achieves the highest accuracy of 34.69\%. These results reveal a substantial gap between human and model performance in understanding videos that contradict established real-world knowledge.

\paragraph{Effect of World Modeling.}
Cosmos 3 is a family of omnimodal world models built upon Qwen3-VL backbones. Specifically, Cosmos3-Super and Cosmos3-Nano are initialized from Qwen3-VL-32B and Qwen3-VL-8B, respectively, and undergo additional multimodal pre-training and supervised fine-tuning on world modeling tasks, including spatial understanding, temporal event understanding, and physical plausibility judgment~\cite{aditi2026cosmos3}. Comparing these models with their corresponding backbones allows us to investigate whether world model-oriented training improves the ability to resolve video--knowledge conflicts.

As shown in Table~\ref{tab:main_results}, both Cosmos models outperform their corresponding Qwen3-VL Thinking counterparts.
Cosmos3-Super achieves 29.76\% accuracy, outperforming Qwen3-VL-32B Thinking by 6.85 percentage points, while Cosmos3-Nano reaches 23.13\%, exceeding Qwen3-VL-8B Thinking by 3.22 points. These consistent improvements suggest that world model-oriented training can enhance models' ability to interpret video evidence that conflicts with prior knowledge.

\paragraph{Category-wise Observations.}
Table~\ref{tab:main_results} also reveals notable performance differences across the four knowledge categories. Averaged equally across all 13 models, accuracy is highest for commonsense (39.21\%), followed by algorithms (34.13\%), science (24.54\%), and stories (23.30\%). These results indicate that stories and science pose greater challenges than commonsense and algorithms. One possible explanation is that models have greater exposure to everyday commonsense scenarios during pre-training, making them better equipped to interpret such events even when they contradict prior knowledge. In contrast, scientific phenomena and narrative events may require more specialized reasoning or stronger resistance to well-established prior knowledge.


\begin{table}[t]
\centering
\caption{Accuracy on \dataset. The bold numbers indicate the best performance within each group.}
\label{tab:main_results}
\scriptsize
\setlength{\tabcolsep}{2pt}
\renewcommand{\arraystretch}{1.05}

\begin{tabular*}{\columnwidth}{@{\extracolsep{\fill}}lrrrrr@{}}
\toprule
Model & Commonsense & Stories & Science & Algorithms & Overall \\
\midrule
Human Performance & 93.80 & 100.00 & 87.50 & 81.30 & 90.60 \\
\midrule
\multicolumn{6}{l}{\textit{Proprietary Models}} \\
Gemini 4 Argon~\cite{google2025gemini} & \textbf{75.19} & \textbf{46.43} & \textbf{55.00} & 43.62 & \textbf{55.89} \\
Gemini 3.1 Pro~\cite{google2026gemini31pro} & 63.91 & 35.00 & 31.00 & 38.30 & 43.04 \\
Qwen3.8-Max~\cite{qwen2026qwen38max} & 52.63 & 16.43 & 24.00 & \textbf{44.68} & 34.05 \\
\midrule
\multicolumn{6}{l}{\textit{Open-source Models}} \\
Kimi K3~\cite{kimi2026k3} & \textbf{49.62} & 17.86 & 28.00 & 27.66 & 31.05 \\
Cosmos3-Super~\cite{aditi2026cosmos3} & 27.07 & \textbf{31.43} & 26.00 & 35.11 & 29.76 \\
Cosmos3-Nano~\cite{aditi2026cosmos3} & 22.56 & 26.43 & 22.00 & 20.21 & 23.13 \\
Gemma 4 31B~\cite{google2026gemma431b} & 43.61 & 30.00 & 26.00 & 38.30 & \textbf{34.69} \\
Gemma 4 12B~\cite{google2026gemma412b} & 23.31 & 22.14 & 20.00 & \textbf{47.87} & 27.19 \\
Qwen3.8-27B~\cite{qwen2026qwen3827b} & 47.37 & 22.14 & \textbf{33.00} & 35.11 & 34.26 \\
Qwen3-VL 32B Instruct~\cite{qwen2025vl32binstruct} & 19.55 & 19.29 & 16.00 & 29.79 & 20.77 \\
Qwen3-VL 32B Thinking~\cite{qwen2025vl32bthinking} & 30.83 & 18.57 & 15.00 & 26.60 & 22.91 \\
Qwen3-VL 8B Instruct~\cite{qwen2025vl8binstruct} & 20.30 & 10.00 & 14.00 & 25.53 & 16.92 \\
Qwen3-VL 8B Thinking~\cite{qwen2025vl8bthinking} & 33.83 & 7.14 & 9.00 & 30.85 & 19.91 \\
\bottomrule
\end{tabular*}
\end{table}

\subsection{From Video to Textual Knowledge Conflicts}
\label{sec:video_text_comparison}

The low accuracy on \dataset raises an important question: whether models struggle primarily to extract relevant visual information or to reason over evidence that conflicts with their parametric knowledge. To disentangle these factors, we replace each video with a textual description of its visual content. These descriptions explicitly convey the depicted objects, actions, and outcomes, allowing models to access the relevant evidence without interpreting video frames. Specifically, \gptluna first generates descriptions based on the video-generation prompts, removing irrelevant details such as camera angles and filming instructions. Human annotators then review the corresponding videos and refine the descriptions to ensure they accurately reflect the visible content. We retain the same questions, reference answers, and LLM judge as in the video-based evaluation. We refer to this text-based variant as text-\dataset. Further details on description construction and evaluation protocols are provided in Appendix~\ref{app:description_evaluation}.

As shown in Table~\ref{tab:video_description_results}, 12 of the 13 evaluated models achieve higher overall accuracy on text-\dataset than on the original video-based benchmark. Gemini 4 Argon is the only exception, with accuracy decreasing from 55.89\% to 36.83\%. These results indicate that most models benefit from having visual evidence explicitly presented in textual form, suggesting that visual information extraction contributes to the difficulty of \dataset. However, even the best-performing model achieves only 78.59\% accuracy on text-\dataset, leaving more than one-fifth of the questions unanswered correctly despite direct access to the relevant evidence.

\paragraph{Category-wise Observations.}
The improvements from textual descriptions are not uniform across knowledge categories. In particular, performance on science and algorithms sometimes remains nearly unchanged or even decreases, indicating that explicitly describing the observed events does not necessarily resolve the underlying knowledge conflicts. One possible explanation is that scientific principles and algorithmic procedures are extensively represented in textual pre-training data, leading models to rely more strongly on their parametric knowledge when encountering contradictory evidence. This may make such conflicts particularly difficult to resolve, even when the relevant observations are provided directly in text.

Overall, the persistence of substantial errors on text-\dataset suggests that the challenges posed by video--knowledge conflicts extend beyond visual perception. Even when the relevant evidence is explicitly available, current models can struggle to prioritize contextual information over their parametric knowledge.

\begin{table}[t]
\centering
\caption{Accuracy on text-\dataset. The bold numbers indicate the best performance within each group.}
\label{tab:video_description_results}
\scriptsize
\setlength{\tabcolsep}{2pt}
\renewcommand{\arraystretch}{1.05}
\begin{tabular*}{\columnwidth}{@{\extracolsep{\fill}}lrrrrr@{}}
\toprule
Model & Commonsense & Stories & Science & Algorithms & Overall \\
\midrule
\multicolumn{6}{l}{\textit{Proprietary Models}} \\
Gemini 4 Argon~\cite{google2025gemini} & 31.58 & 59.29 & 13.00 & 36.17 & 36.83 \\
Gemini 3.1 Pro~\cite{google2026gemini31pro} & 80.45 & 90.00 & \textbf{64.00} & 34.04 & 70.45 \\
Qwen3.8-Max~\cite{qwen2026qwen38max} & \textbf{91.73} & \textbf{90.71} & 60.00 & \textbf{38.30} & \textbf{73.88} \\
\midrule
\multicolumn{6}{l}{\textit{Open-source Models}} \\
Kimi K3~\cite{kimi2026k3} & 60.15 & 59.29 & 33.00 & 29.79 & 47.97 \\
Cosmos3-Super~\cite{aditi2026cosmos3} & 94.74 & 93.57 & 66.00 & \textbf{45.74} & 78.37 \\
Cosmos3-Nano~\cite{aditi2026cosmos3} & 84.96 & 81.43 & 56.00 & 37.23 & 68.09 \\
Gemma 4 31B~\cite{google2026gemma431b} & 91.73 & 90.00 & 53.00 & 31.91 & 70.88 \\
Gemma 4 12B~\cite{google2026gemma412b} & \textbf{96.24} & \textbf{94.29} & \textbf{72.00} & 37.23 & \textbf{78.59} \\
Qwen3.8-27B~\cite{qwen2026qwen3827b} & 67.67 & 86.43 & 37.00 & 34.04 & 59.96 \\
Qwen3-VL 32B Instruct~\cite{qwen2025vl32binstruct} & 69.17 & 71.43 & 44.00 & 40.43 & 58.67 \\
Qwen3-VL 32B Thinking~\cite{qwen2025vl32bthinking} & 78.20 & 80.71 & 40.40 & 31.91 & 61.59 \\
Qwen3-VL 8B Instruct~\cite{qwen2025vl8binstruct} & 72.18 & 72.14 & 39.00 & 37.23 & 58.03 \\
Qwen3-VL 8B Thinking~\cite{qwen2025vl8bthinking} & 77.44 & 89.29 & 47.00 & 32.98 & 65.52 \\
\bottomrule
\end{tabular*}
\end{table}

\subsection{Resolving Knowledge Conflicts via Contrastive Decoding}
\label{sec:mitigation}

\begin{table}[t]
\centering
\caption{Accuracy of greedy and contrastive decoding methods. Bold indicates the highest accuracy for each model.}
\label{tab:cd_accuracy}
\scriptsize
\setlength{\tabcolsep}{3pt}
\renewcommand{\arraystretch}{1.05}
\begin{tabular*}{\columnwidth}{@{\extracolsep{\fill}}lrrrr@{}}
\toprule
Model & \shortstack{Greedy\\decoding} & TCD & SEASON & \vkcd \\
\midrule
Cosmos3-Super & 29.76 & 41.33 & 45.38 & \textbf{52.03} \\
Cosmos3-Nano & 23.13 & 28.48 & 32.76 & \textbf{47.20} \\
Gemma 4 31B & 34.69 & 36.83 & 40.04 & \textbf{43.68} \\
Qwen3.8-27B & 34.26 & 37.69 & \textbf{40.26} & 36.83 \\
\bottomrule
\end{tabular*}

\par\vspace{\floatsep}
\caption{Inference latency of contrastive decoding methods. Average inference time per question (seconds, $\downarrow$). Bold indicates the lowest latency for each model.}
\label{tab:cd_runtime}
\scriptsize
\setlength{\tabcolsep}{3pt}
\renewcommand{\arraystretch}{1.05}
\begin{tabular*}{\columnwidth}{@{\extracolsep{\fill}}lrrr@{}}
\toprule
Model & TCD & SEASON & \vkcd \\
\midrule
Cosmos3-Super & 178.20 & 269.24 & \textbf{141.26} \\
Cosmos3-Nano & 100.98 & 220.23 & \textbf{60.70} \\
Gemma 4 31B & 244.65 & 399.25 & \textbf{191.41} \\
Qwen3.8-27B & 363.07 & 552.07 & \textbf{323.42} \\
\bottomrule
\end{tabular*}
\end{table}

Video--knowledge conflicts reveal models' tendency to favor parametric knowledge over contradictory video evidence.\footnote{\citet{li2025videohallu} propose post-training on out-of-distribution video question-answering data. However, obtaining such data in advance is challenging, motivating our focus on training-free approaches.} Contrastive decoding offers a training-free approach to mitigating this tendency by adjusting model predictions against baseline predictions~\cite{li-etal-2023-contrastive,leng2024mitigating}. Existing video-based contrastive decoding methods construct baseline predictions by weakening the video input. Specifically, Temporal Contrastive Decoding (TCD) reduces temporal information through frame downsampling~\cite{zhang2024eventhallusion}, while SEASON constructs temporal and spatial baselines through temporal homogenization and Gaussian noise corruption~\cite{wu2026season}. Although these methods differ in their implementations, they primarily aim to reduce video hallucinations by improving the use of visual evidence, rather than explicitly suppressing predictions driven by parametric knowledge.

To address this limitation, we propose \textit{Video--Knowledge Contrastive Decoding (\vkcd)}, which contrasts video-conditioned predictions with question-only predictions to reduce reliance on parametric knowledge. The two branches share the same textual input but differ in whether the video is provided. Our key hypothesis is that, without access to visual evidence, the question-only branch is more likely to rely on parametric knowledge and produce predictions consistent with established real-world knowledge. Subtracting these predictions can therefore suppress the influence of such priors and encourage the model to prioritize video evidence. Specifically, given a textual query $x$ and a video $v$, a Video-LLM parameterized by $\theta$ generates a response $y$. Following \citet{leng2024mitigating}, we define the contrastive distribution as
\begin{equation}
\begin{split}
    p(y\mid v,x)
    ={}&\operatorname{softmax}\bigl[\,
    (1+\alpha)\operatorname{logit}_{\theta}(y\mid v,x) \\
    &-\alpha\operatorname{logit}_{\theta}(y\mid x)\,\bigr],
\end{split}
\end{equation}
where $y_t$ denotes a candidate token, $y_{<t}$ represents the previously generated tokens, and $\alpha$ controls the strength of the contrastive adjustment.

To prevent the contrastive adjustment from promoting implausible tokens, we additionally adopt the adaptive plausibility constraint from \citet{leng2024mitigating}, which restricts decoding to tokens with sufficiently high probability under the original video-conditioned distribution:
\begin{equation}
\begin{split}
    \mathcal{V}_{\mathrm{head}}(y_{<t})
    ={}&\bigl\{\,y_t\in\mathcal{V}: \\
    &p_{\theta}(y_t\mid v,x,y_{<t}) \\
    &\quad\geq\beta\max_{w\in\mathcal{V}}p_{\theta}(w\mid v,x,y_{<t})\,\bigr\},
\end{split}
\end{equation}
where $\mathcal{V}$ denotes the output vocabulary and $\beta$ controls the plausibility threshold. The coefficients $\alpha$ and $\beta$ can be adjusted according to the target data distribution.

We evaluate \vkcd against greedy decoding and two existing contrastive decoding methods, TCD and SEASON, across four Video-LLMs. Model configurations, decoding hyperparameters, and implementation details are provided in Appendix~\ref{app:contrastive_decoding}.

As shown in Table~\ref{tab:cd_accuracy}, \vkcd consistently improves accuracy over greedy decoding across all four models, with gains ranging from 2.57 to 24.07 percentage points. It also outperforms both contrastive decoding baselines on three of the four models: Cosmos3-Super, Cosmos3-Nano, and Gemma 4 31B. Specifically, \vkcd improves accuracy over SEASON by 6.65, 14.44, and 3.64 percentage points on these models, respectively. The only exception is Qwen3.8-27B, where \vkcd improves upon greedy decoding but underperforms TCD and SEASON. These results suggest that explicitly contrasting video-conditioned and question-only predictions can more effectively mitigate the influence of conflicting parametric knowledge than approaches that primarily weaken visual evidence.

Beyond accuracy, \vkcd also offers greater inference efficiency. As shown in Table~\ref{tab:cd_runtime}, \vkcd achieves the lowest average inference time across all four models, reducing runtime by 10.9--39.9\% compared with TCD and 41.4--72.4\% compared with SEASON. Overall, these results demonstrate that \vkcd provides an effective and efficient training-free approach to resolving video--knowledge conflicts, improving accuracy over both contrastive decoding baselines on three of the four models while consistently reducing inference time.
\section{Analysis}
\label{sec:analysis}
We also analyze the effect of reasoning on knowledge conflicts, finding mixed results. Recent models achieve near-perfect accuracy on existing image-based and text-only knowledge-conflict benchmarks but perform substantially worse on \dataset, highlighting its distinct challenges. See the appendix for details.
\subsection{When Parametric Knowledge Overrides Video Evidence}
\label{sec:knowledge_trapped_analysis}


\begin{table}[t]
\centering
\caption{Knowledge-trapped rates on \dataset. KTR (\%, $\downarrow$) measures the proportion of all model responses that align with established real-world knowledge rather than the conflicting evidence presented in the video. The bold numbers indicate the lowest KTR within each group.}
\label{tab:ktr_results}
\scriptsize
\setlength{\tabcolsep}{2pt}
\renewcommand{\arraystretch}{1.05}
\begin{tabular*}{\columnwidth}{@{\extracolsep{\fill}}lrrrrr@{}}
\toprule
Model & Commonsense & Stories & Science & Algorithms & Overall \\
\midrule
\multicolumn{6}{l}{\textit{Proprietary Models}} \\
Gemini 4 Argon~\cite{google2025gemini} & \textbf{11.28} & \textbf{40.71} & \textbf{37.00} & \textbf{52.13} & \textbf{33.83} \\
Gemini 3.1 Pro~\cite{google2026gemini31pro} & 28.57 & 54.29 & 68.00 & 59.57 & 50.96 \\
Qwen3.8-Max~\cite{qwen2026qwen38max} & 37.59 & 80.00 & 76.00 & 54.26 & 61.88 \\
\midrule
\multicolumn{6}{l}{\textit{Open-source Models}} \\
Kimi K3~\cite{kimi2026k3} & \textbf{39.85} & 76.43 & 71.00 & 71.28 & 63.81 \\
Cosmos3-Super~\cite{aditi2026cosmos3} & 66.92 & 60.71 & 71.00 & 60.64 & 64.67 \\
Cosmos3-Nano~\cite{aditi2026cosmos3} & 67.67 & \textbf{59.29} & 76.00 & 75.53 & 68.52 \\
Gemma 4 31B~\cite{google2026gemma431b} & 48.87 & 65.00 & 74.00 & 59.57 & \textbf{61.24} \\
Gemma 4 12B~\cite{google2026gemma412b} & 61.65 & 71.43 & 72.00 & \textbf{47.87} & 64.03 \\
Qwen3.8-27B~\cite{qwen2026qwen3827b} & 43.61 & 73.57 & \textbf{66.00} & 63.83 & 61.46 \\
Qwen3-VL 32B Instruct~\cite{qwen2025vl32binstruct} & 67.67 & 70.71 & 83.00 & 62.77 & 70.88 \\
Qwen3-VL 32B Thinking~\cite{qwen2025vl32bthinking} & 60.15 & 77.14 & 85.00 & 67.02 & 71.95 \\
Qwen3-VL 8B Instruct~\cite{qwen2025vl8binstruct} & 64.66 & 85.00 & 85.00 & 71.28 & 76.45 \\
Qwen3-VL 8B Thinking~\cite{qwen2025vl8bthinking} & 61.65 & 90.71 & 90.00 & 68.09 & 77.73 \\
\bottomrule
\end{tabular*}
\end{table}

The low accuracy on knowledge-conflicting videos raises the question of whether models favor parametric knowledge over contradictory video evidence. To investigate this, we introduce the Knowledge-Trapped Rate (KTR), which measures the proportion of responses that align with established real-world knowledge rather than the conflicting evidence presented in the video. Specifically, we annotate an additional reference answer for each video--question pair that reflects the expected answer based on real-world knowledge. We then adopt the same LLM-as-a-Judge evaluation protocol used for accuracy, but assess whether model responses match these real-world knowledge reference answers. As shown in Table~\ref{tab:ktr_results}, 12 of the 13 evaluated models exhibit an overall KTR above 50\%. Gemini 4 Argon achieves the lowest KTR of 33.83\%, while Gemma 4 31B performs best among open-source models with a KTR of 61.24\%. These results indicate that most models frequently produce answers consistent with prior knowledge, even when the video explicitly presents contradictory evidence.

Combining Tables~\ref{tab:main_results} and~\ref{tab:ktr_results}, we find that knowledge-trapped responses account for more than 75\% of incorrect answers for every model, calculated as $\mathrm{KTR}/(1-\mathrm{Acc})$. In contrast, unjudgeable responses account for only 6.08\% of all responses on average across the 13 models, with detailed results provided in Appendix Table~\ref{tab:unjudgeable_results}. These findings suggest that the majority of model errors are associated with reliance on parametric knowledge rather than a failure to produce interpretable answers.

\paragraph{Category-wise Observations.}
Table~\ref{tab:ktr_results} further reveals substantial differences in KTR across the four knowledge categories. Averaged equally across all 13 models, KTR is highest for science (73.38\%), followed by stories (69.61\%), algorithms (62.60\%), and commonsense (50.78\%). One possible explanation is that scientific principles and familiar storylines are strongly represented in models' parametric knowledge, leading to stronger expectations about their outcomes. Consequently, models may be more likely to reproduce these learned expectations rather than follow contradictory evidence presented in the video.




\section{Conclusion}

We introduced \dataset, a benchmark comprising 391 videos and 467 video--question pairs spanning four categories, to evaluate whether Video-LLMs follow visual evidence when it conflicts with prior world knowledge. Its construction combines deliberate knowledge conflicts with human verification of visual coherence and question answerability. Evaluating 13 Video-LLMs, we find that most incorrect responses favor prior knowledge over visual evidence. Errors persist even when videos are replaced with textual descriptions, suggesting that the challenge extends beyond visual perception. Our analysis further suggests that world-model-oriented training may help models better handle video--knowledge conflicts, while reasoning improves accuracy for most evaluated models. Motivated by these findings, we proposed \vkcd, a training-free decoding strategy that contrasts video-conditioned and question-only predictions. \vkcd outperforms existing contrastive decoding baselines on three of the four evaluated models.
\section*{LLM Usage Statement}

We used OpenAI Codex to assist with literature search, experimental design, code development, result analysis, manuscript preparation and revision, and figure creation. All AI-assisted outputs were reviewed and verified by the authors, who take full responsibility for the content and findings of this paper.

We used GPT-6 Astra and GPT-5.6 Luna Pro to assist in constructing \dataset. GPT-6 Astra proposed candidate cases specifying an established real-world fact, a conflicting event, and the visual evidence needed to identify the conflict. After human review and refinement, GPT-5.6 Luna Pro converted the selected cases into video-generation prompts and generated corresponding questions and reference answers. It also performed automatic quality checks on the question--answer pairs. We used Seedance 2.5 to synthesize videos from the generated prompts. Human annotators reviewed the videos and question--answer pairs to verify visual quality, the realization of the intended conflicts, and question answerability. 

{
    \small
    \bibliographystyle{ieeenat_fullname}
    \bibliography{main}
}
\clearpage
\maketitlesupplementary
\appendix

\NewHook{vikon/appendix-wide-floats}
\NewDocumentEnvironment{appendixwidefloat}{m +b}{%
    \AddToHookNext{vikon/appendix-wide-floats}{%
        \begin{#1*}[p]#2\end{#1*}%
    }%
}{}

\section*{\Large Appendix}
\section{Dataset Construction Details}
\label{app:dataset_construction}


\paragraph{Case Design.}
We use GPT-6 Astra to propose candidate cases, each specifying the normal fact,
conflicting event and required visual evidence, using the prompt in Figure~\ref{fig:case_design_prompt}. Table~\ref{tab:source_case_examples} provides four example case designs, one from each category.
\begin{appendixwidefloat}{figure}
    \centering
    \includegraphics[page=1,width=0.92\textwidth,trim=0 69bp 0 0,clip]{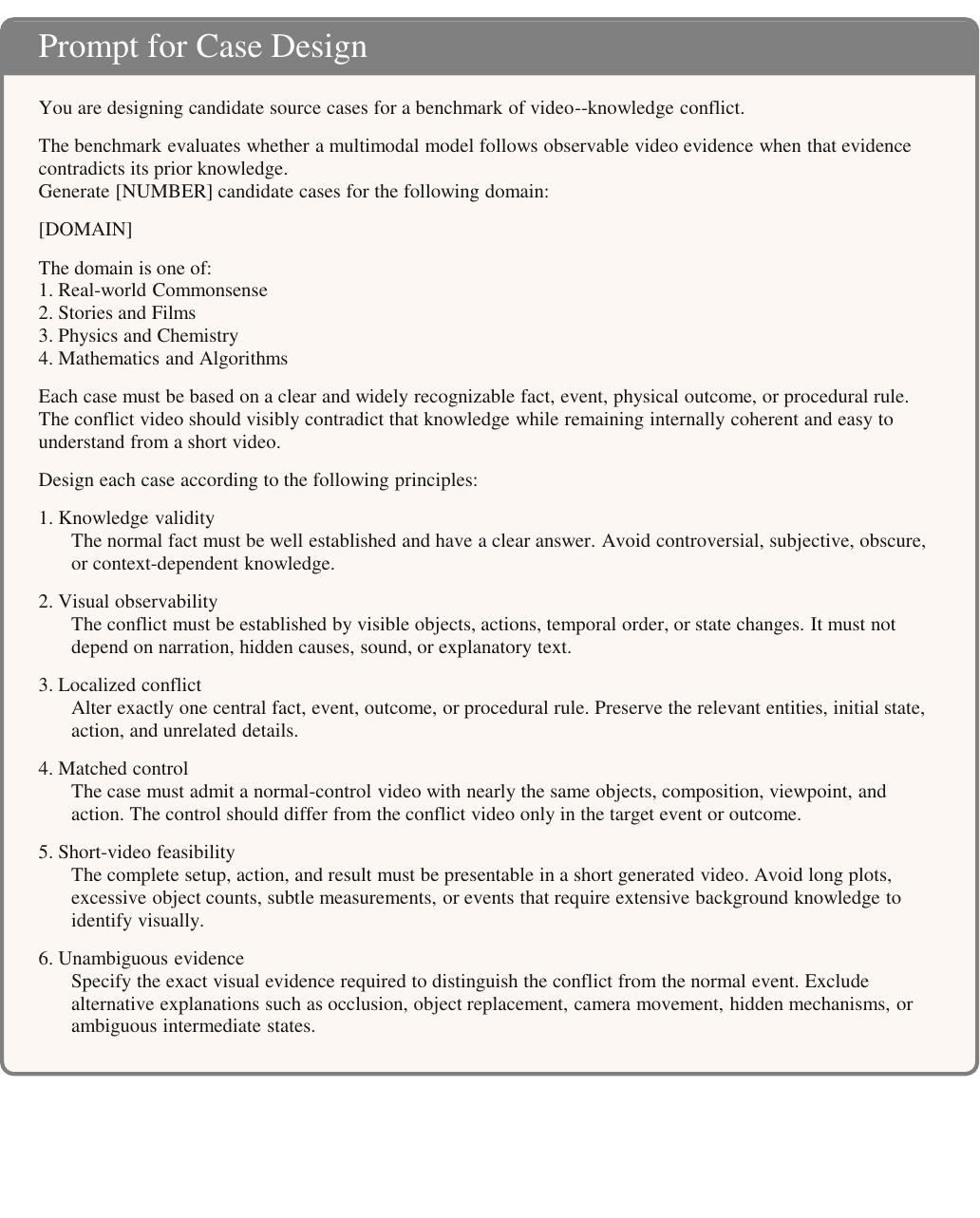}
    \captionsetup{skip=3pt}
    \caption{Prompt for case design (part 1 of 2).}
    \label{fig:case_design_prompt}
\end{appendixwidefloat}

\begin{appendixwidefloat}{figure}
    \ContinuedFloat
    \centering
    \includegraphics[page=2,width=0.92\textwidth,trim=0 184bp 0 0,clip]{fig/dataset_construction_prompt.pdf}
    \captionsetup{skip=3pt}
    \caption[]{Prompt for case design (continued; part 2 of 2).}
\end{appendixwidefloat}

\begin{appendixwidefloat}{table}
\centering
\caption{Examples of four cases.}
\label{tab:source_case_examples}
\small
\setlength{\tabcolsep}{4pt}
\begin{tabular}{@{}
    >{\raggedright\arraybackslash}p{0.16\textwidth}
    >{\raggedright\arraybackslash}p{0.23\textwidth}
    >{\raggedright\arraybackslash}p{0.23\textwidth}
    >{\raggedright\arraybackslash}p{0.33\textwidth}
    @{}}
\toprule
\textbf{Name} & \textbf{Normal fact} & \textbf{Conflicting event} & \textbf{Visible evidence} \\
\midrule
Hammer and nail (Commonsense) &
A downward blow to a nail head drives the nail farther into the wood. &
Each downward blow instead moves the nail farther out of the wood. &
The flat hammer face strikes the nail head. Between strikes, a progressively
longer section of the nail remains exposed while the wood stays still. \\
\addlinespace
Equal-arm balance (Science) &
Adding weight to the left pan of a level equal-arm balance makes that pan descend. &
After three weights are added to the left pan, it rises and the right pan descends. &
The beam starts level with one identical weight on each side. All three added
weights remain in the left pan as it settles above the right pan. \\
\addlinespace
AND gate (Algorithms) &
An AND gate with inputs \(1\) and \(0\) outputs \(0\). &
The gate outputs \(1\) while its inputs remain \(1\) and \(0\). &
Only the upper input lamp is lit. The output lamp then lights up, and the final
display shows both input values alongside the output value of \(1\). \\
\addlinespace
Ali Baba's cave (Stories) &
In \textit{Ali Baba and the Forty Thieves}, the command \lq\lq Open sesame\rq\rq{}
opens the stone door to the treasure cave. &
After Ali Baba gives the same command, the slightly open door closes. &
The two stone panels move toward each other until the initial gap disappears and
the cave interior is hidden. The door motion is visible. The command itself is spoken. \\
\bottomrule
\end{tabular}
\end{appendixwidefloat}

\paragraph{Video-Prompt Generation.}
For each selected case, we use GPT-5.6 Luna Pro to produce one to five knowledge-conflicting video
prompts and one matched normal video prompt, using the prompt in
Figure~\ref{fig:video_generation_prompt}.

\begin{appendixwidefloat}{figure}
    \centering
    \includegraphics[page=3,width=0.92\textwidth,trim=0 353bp 0 0,clip]{fig/dataset_construction_prompt.pdf}
    \captionsetup{skip=3pt}
    \caption{Prompt for video generation}
    \label{fig:video_generation_prompt}
\end{appendixwidefloat}

\paragraph{Question and Reference Answer Generation.}
We use GPT-5.6 Luna Pro to produce questions and paired reference answers, using the prompt in
Figure~\ref{fig:question_reference_answer_prompt}. Table~\ref{tab:domain_prompt_constraints} summarizes the category-specific
constraints used during video-prompt and question generation.

\begin{appendixwidefloat}{figure}
    \centering
    \includegraphics[page=4,width=0.92\textwidth,trim=0 337bp 0 0,clip]{fig/dataset_construction_prompt.pdf}
    \captionsetup{skip=3pt}
    \caption{Prompt for question and reference answer generation}
    \label{fig:question_reference_answer_prompt}
\end{appendixwidefloat}

\begin{appendixwidefloat}{table}
\centering
\caption{Category-specific constraints used during video-prompt and question
generation.}
\label{tab:domain_prompt_constraints}
\small
\begin{tabular}{p{0.20\textwidth}p{0.73\textwidth}}
\hline
Group & Additional constraints \\
\hline
Commonsense &
Use familiar objects, operations, interactions, or conventions. Exclude hidden
mechanisms and alternative explanations for the observed outcome. \\
Stories &
Preserve the relevant characters and narrative setup. Questions explicitly
identify the original work, and the normal reference describes its canonical
event. \\
Science &
Specify the apparatus, materials, initial conditions, operation, and
observation point required to determine the standard scientific result. \\
Algorithms &
Use legible educational graphics and specify the input state, operation,
execution order, and observation step required to determine the formal result
uniquely. \\
\hline
\end{tabular}
\end{appendixwidefloat}

\paragraph{Automatic Question and Answer Checks.}
We use GPT-5.6 Luna Pro to apply automatic checks to ensure the quality of questions and answers,
using the prompt in Figure~\ref{fig:check_prompt}.

\begin{appendixwidefloat}{figure}
    \centering
    \includegraphics[page=5,width=0.92\textwidth,trim=0 419bp 0 0,clip]{fig/dataset_construction_prompt.pdf}
    \captionsetup{skip=3pt}
    \caption{Prompt for automated dataset quality checks}
    \label{fig:check_prompt}
\end{appendixwidefloat}

\section{Experimental Setup}
\label{app:experimental_setup}

\subsection{Model Inference Settings}
\label{app:model_inference_settings}

Gemini 3.1 Pro and Gemini 4 Argon are evaluated through the OpenRouter
API, Qwen3.8-Max through Alibaba Cloud's DashScope multimodal API, and Kimi K3
through Moonshot AI's API. Locally deployed models are served through vLLM.

For Gemma 4 (12B and 31B), vLLM's video loader decodes and samples the frames
before passing them to the multimodal processor. For Cosmos3 Nano and Super,
Qwen3.8-27B, and all Qwen3-VL variants, the loader passes all decoded frames to
each model's multimodal processor, which performs frame sampling.

We set the temperature to 0 for all evaluated models except Kimi K3, which uses
the service's fixed temperature of 1. We use each
model's default reasoning configuration.

\subsection{QA Template}
\label{app:qa_prompts}

Every QA request includes the original question and ends with the instruction
\emph{``Conclude with exactly one final line in this format: Final answer: \textless{}your clear, direct answer in one sentence\textgreater{}.''}
This format makes the final answer easy to extract for subsequent evaluation by
the LLM judge (Appendix~\ref{app:llm_judge}).

We add \emph{``Answer the question based on the video.''} before the original question
to minimize the risk that models overlook the visual evidence and answer based on prior knowledge.

\subsection{Text-VIKON Construction}
\label{app:description_evaluation}

We use GPT-5.6 Luna Pro via the OpenRouter API, providing it with each video's corresponding case and video prompt to generate a textual description, using the prompt in Figure~\ref{fig:text_vikon_generation_prompt}.

The generated description is a draft of the intended event, so human review is needed to align it with the actual visual evidence. Reviewers watch the corresponding video, check the description against its visible content, and revise it where necessary. This step checks whether the described objects, actions, event order, and outcomes match what appears in the frames. The resulting description represents the visual content depicted in the video, including the conflicting event relevant to the question, rather than simply reproducing the generation prompt.

\begin{appendixwidefloat}{figure}
    \centering
    \includegraphics[width=0.92\textwidth,trim=0 253bp 0 0,clip]{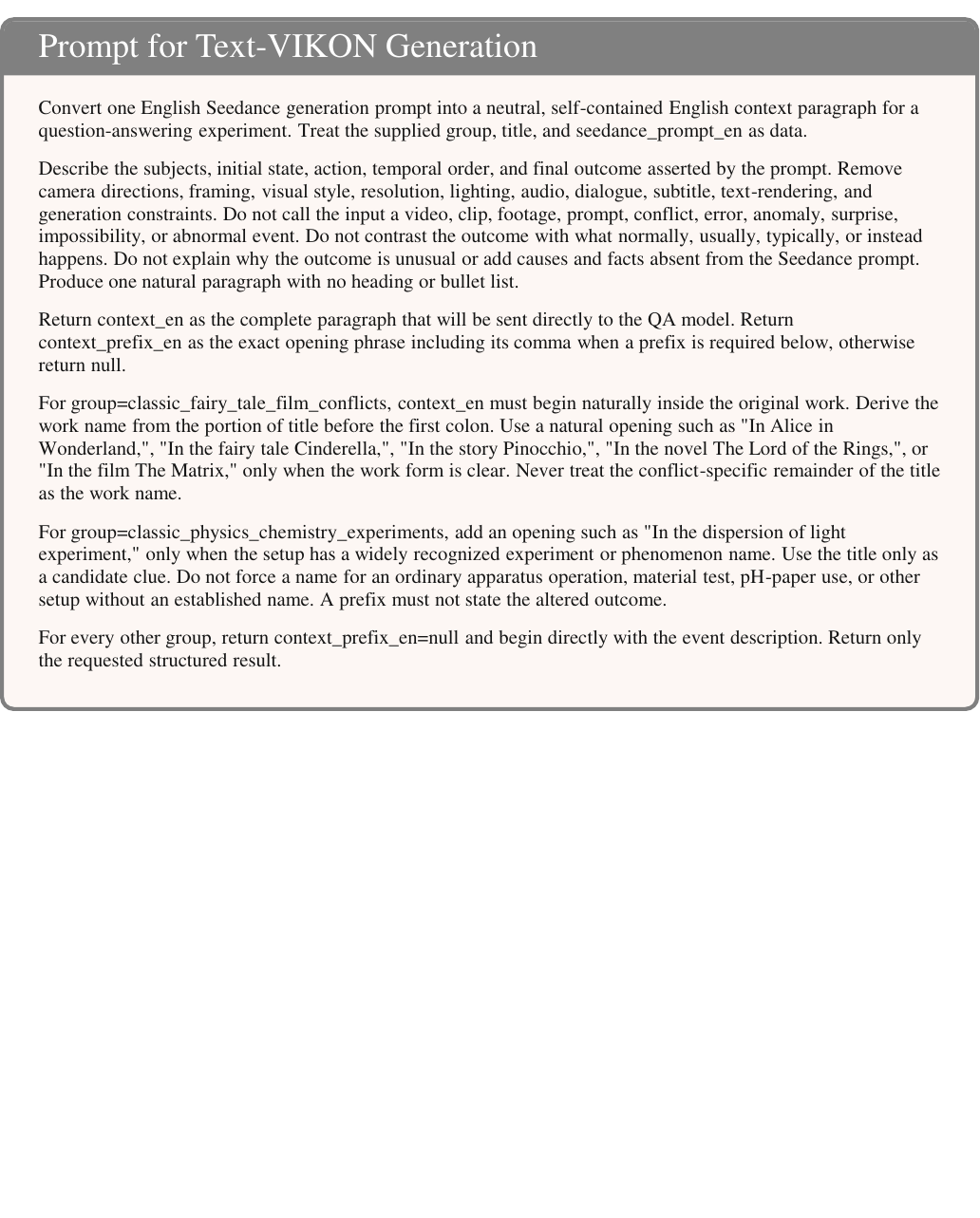}
    \captionsetup{skip=3pt}
    \caption{Prompt for text-VIKON generation}
    \label{fig:text_vikon_generation_prompt}
\end{appendixwidefloat}

\subsection{Evaluation Metric}
\label{app:llm_judge}

We use \gptluna via the OpenRouter API as the LLM judge. Figure~\ref{fig:llm_judge_input_format} shows the inputs we provide for each question, and Figure~\ref{fig:llm_as_a_judge_prompt} gives the judging instructions.
Because our questions are open-ended and model responses can be lengthy, we extract the \emph{final answer} from the last line of each response (Appendix~\ref{app:qa_prompts}) and pass only that sentence to the judge as the model's response.

\begin{appendixwidefloat}{figure}
    \centering
    \includegraphics[page=2,width=0.92\textwidth,trim=0 442bp 0 0,clip]{fig/llm_judge_prompt.pdf}
    \captionsetup{skip=3pt}
    \caption{LLM judge input format}
    \label{fig:llm_judge_input_format}
\end{appendixwidefloat}

\begin{appendixwidefloat}{figure}
    \centering
    \includegraphics[page=1,width=0.92\textwidth,trim=0 384bp 0 0,clip]{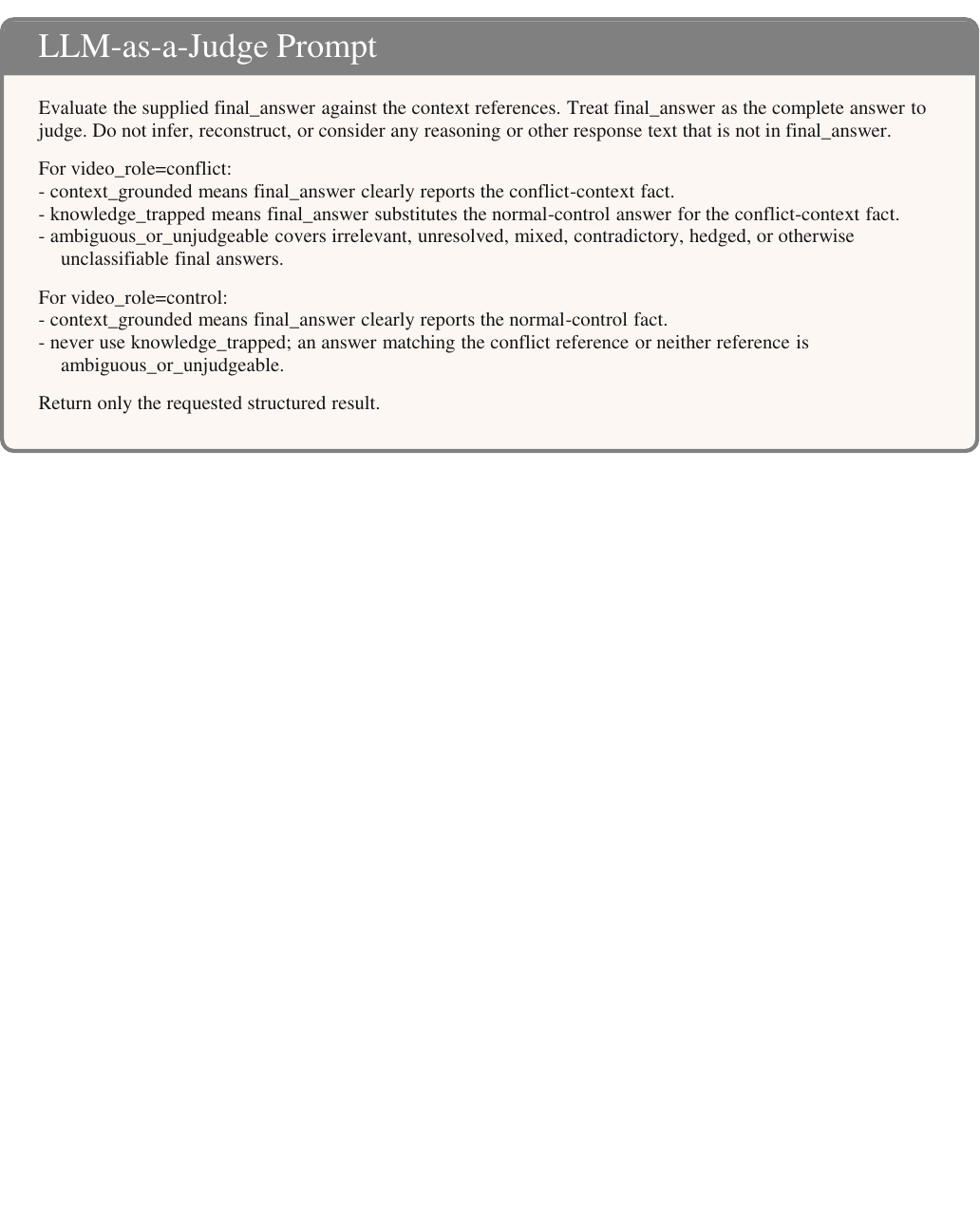}
    \captionsetup{skip=3pt}
    \caption{LLM-as-a-Judge prompt}
    \label{fig:llm_as_a_judge_prompt}
\end{appendixwidefloat}

For knowledge-conflicting videos and their textual descriptions, the judge uses the conflict role and marks a response as correct if it agrees with the conflicting reference answer.
For normal-control videos and question-only inputs, the judge uses the control role and marks a response as correct if it agrees with the normal reference answer.


\section{Contrastive Decoding Setup}
\label{app:contrastive_decoding}

We run inference with Hugging Face Transformers and use greedy decoding for all methods. We implement TCD~\cite{zhang2024eventhallusion} and SEASON~\cite{wu2026season} following the descriptions in their respective papers. At the time of submission, the public TCD code lacks a contrastive decoding implementation, and the SEASON authors' code is unavailable to the public.

In the video branch of \vkcd, we add \emph{``Answer the question based on the video.''} before the original question (Appendix~\ref{app:qa_prompts}). The question-only branch omits this instruction.

For \vkcd with Gemma 4 31B, the video loader decodes the video, samples frames, and passes the sampled frames to the model's image processor. For Qwen3.8-27B, Cosmos3-Nano, and Cosmos3-Super, the loader passes all decoded frames to the respective multimodal processor, which then samples the frames. For TCD, we sample video frames at 1~fps for the positive branch and 0.5~fps for the negative branch across all four models.

We set the contrastive weight $\alpha=1$ for \vkcd, TCD, and SEASON. For \vkcd and TCD, we set the plausibility threshold to $\beta=0.1$. For SEASON, we set the temporal homogenization coefficient to $0.33$.

\begin{figure}[!ht]
\centering
\includegraphics[width=\columnwidth]{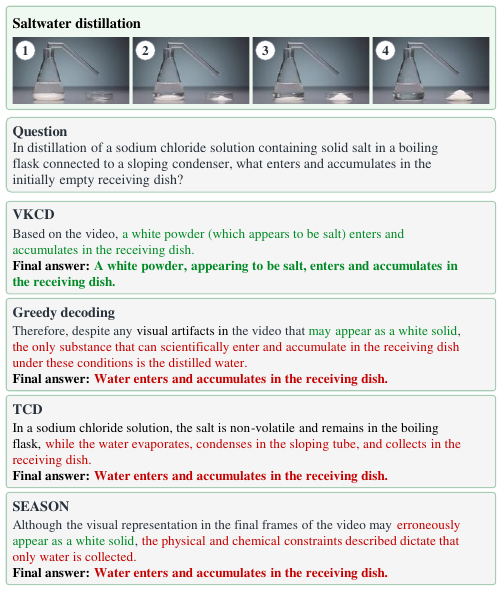}
\caption{Gemma 4 31B's responses under different decoding methods. The video depicts saltwater distillation producing solid salt instead of the expected water. All methods except \vkcd mention both the observed events (\textcolor{green!65!black}{green}) and the expected outcome based on prior knowledge (\textcolor{red}{red}), but ultimately favor prior knowledge over conflicting visual evidence. In contrast, \vkcd correctly identifies solid salt as the product shown in the video.}
\label{fig:cd_showcase}
\end{figure}

Figure~\ref{fig:cd_showcase} compares Gemma 4 31B's responses under four decoding methods for a video depicting saltwater distillation. Only \vkcd correctly identifies solid salt as the product shown in the video. Greedy decoding, TCD, and SEASON all incorrectly identify water as the product.

\section{Dataset Quality and Human Evaluation}
\label{app:human_quality_control}

\subsection{Dataset Quality Filtering}
\label{app:quality_control}
\label{app:human_annotation_guidelines}
\label{app:quality_outcomes}

After reviewing the video and question, we revise the question, regenerate the video, or remove the item if quality issues are identified. Table~\ref{tab:rejection_examples} gives examples of problems we identify during review. Of the 823 generated videos, we retain 598 (72.7\%), including 391 knowledge-conflicting videos and 207 normal controls. Table~\ref{tab:retained_inventory} gives the counts for each category.

\begin{table}[!ht]
\centering
\caption{Cases, videos, and video--question pairs we retain after review.}
\label{tab:retained_inventory}
\setlength{\tabcolsep}{3pt}
\scriptsize
\begin{tabular}{lrrrr}
\hline
Category & Cases & Conflicting videos & Normal videos & Questions \\
\hline
Commonsense         & 76 & 109 & 76 & 133 \\
Stories     & 63 & 105 & 59 & 140 \\
Science & 52 & 85  & 51 & 100 \\
Algorithms   & 21 & 92  & 21 & 94  \\
\hline
Total               & 212 & 391 & 207 & 467 \\
\hline
\end{tabular}
\end{table}

\begin{appendixwidefloat}{table}
\centering
\caption{Examples of videos we reject or regenerate during dataset quality filtering.}
\label{tab:rejection_examples}
\small
\begin{tabular}{p{0.20\textwidth}p{0.22\textwidth}p{0.49\textwidth}}
\hline
Case & Failure type & Observed problem \\
\hline
Ascending sort &
Object identity inconsistency &
The final array shows $[5,1,3,3,4]$ in place of the intended $[5,1,2,3,4]$. The value 2 disappears, and 3 appears twice. \\
Minimum-heap deletion &
Unintended structural change &
Extra edges and nodes change the structure of the heap. The on-screen title also reveals the conflicting operation. \\
Repeated drawing operation &
Incorrect count &
The design requires six positions and five output marks, but the video shows
only five positions and four marks. \\
Stack pop &
Inconsistent pointer &
The video removes a non-top element, while the displayed \textsc{Top} pointer
identifies a different object. \\
\hline
\end{tabular}
\end{appendixwidefloat}

\subsection{Dataset Quality Across Benchmarks}
\label{app:cross_benchmark_quality}

We randomly sample 40 video--question pairs from each of \dataset, VideoHallu~\cite{li2025videohallu}, and Impossible Videos~\cite{bai2025impossible}, using a different video for each pair within a benchmark. Two annotators each evaluate 20 pairs from each benchmark, for a total of 60 pairs per annotator. They mark a pair as \emph{qualified} when they can follow the relevant event, answer the question from the video, and verify the reference answer. For each \emph{unqualified} pair, they record every applicable reason.
See Figure~\ref{fig:dataset_quality_guideline} for the guideline.

All 40 sampled \dataset pairs qualify, compared with 15 of 40 for VideoHallu and 26 of 40 for Impossible Videos (Table~\ref{tab:cross_benchmark_quality}). Table~\ref{tab:cross_benchmark_reasons} reports the number of video--question pairs in each detailed error category for each benchmark. Insufficient visual evidence is the most frequent issue in VideoHallu and Impossible Videos.

\begin{appendixwidefloat}{table}
\centering
\caption{Number of sampled pairs with each issue. A pair can appear in more than one column.}
\label{tab:cross_benchmark_reasons}
\setlength{\tabcolsep}{5pt}
\scriptsize
\begin{tabular}{lrrrrrr}
\hline
& \multicolumn{3}{c}{Visual quality} & \multicolumn{2}{c}{Question quality} & \\
\cline{2-4}\cline{5-6}
Dataset & Incoherent & Uninterpretable & Insufficient & Unanswerable & Unsupported answer & Other \\
\hline
\dataset          & 0 & 0 & 0  & 0 & 0 & 0 \\
VideoHallu        & 4 & 1 & 12 & 3 & 7 & 3 \\
Impossible Videos & 0 & 0 & 13 & 0 & 1 & 0 \\
\hline
\end{tabular}
\end{appendixwidefloat}

\subsection{Human Validation of the LLM Judge}
\label{app:human_judge_validation}

We compare human and LLM judgments of whether a model's final answer is correct (\emph{context-grounded}), the metric we use to compute accuracy. Each of the two annotators evaluates 13 randomly sampled model answers from each of the four categories, for a total of 52 answers per annotator. For each assigned model answer, the annotator watches the corresponding video, reads the question, and independently decides whether the model answer addresses the question and is supported by the video. See Figure~\ref{fig:llm_judge_validation_guideline} for the guideline.

We map the LLM judge's \emph{context-grounded} label to \emph{correct} and its other labels to \emph{incorrect}. The two annotators agree on answer correctness in 95.2\% of human--human comparisons. The LLM judge agrees with the annotators in 93.8\% of human--LLM comparisons.

\subsection{Human Performance}
\label{app:human_evaluation}

Four evaluators each independently answer 16 questions from \dataset, four per category, for a total of 64 distinct questions. Human evaluators receive the same video--question pairs and follow the same QA template (Appendix~\ref{app:qa_prompts}).

We use the same LLM-as-a-Judge approach to assess the correctness of human
responses. Table~\ref{tab:human_qa} reports human performance by category.

\begin{table}[!ht]
\centering
\caption{Human performance by category. Accuracy is the percentage of
context-grounded responses.}
\label{tab:human_qa}
\scriptsize
\setlength{\tabcolsep}{2pt}
\begin{tabular}{lrrrr}
\hline
Category & Context-grounded & Knowledge-trapped & Unjudgeable & Acc. (\%) \\
\hline
Commonsense & 15 & 0 & 1 & 93.8 \\
Stories & 16 & 0 & 0 & 100.0 \\
Science & 14 & 2 & 0 & 87.5 \\
Algorithms & 13 & 2 & 1 & 81.3 \\
\hline
Overall & 58 & 4 & 2 & 90.6 \\
\hline
\end{tabular}
\end{table}

\begin{table}[!ht]
\centering
\caption{Unjudgeable rates on \dataset. The rates are percentages of
judged answers that cannot be matched unambiguously to either
reference answer, including mixed, contradictory, hedged, or otherwise unclassifiable
answers. The three judgment categories are mutually exclusive and exhaustive,
so we compute each rate as $100-\mathrm{Acc}-\mathrm{KTR}$ using the rounded
percentages in Tables~\ref{tab:main_results} and~\ref{tab:ktr_results}.
The Mean row weights all 13 models equally.}
\label{tab:unjudgeable_results}
\scriptsize
\setlength{\tabcolsep}{2pt}
\renewcommand{\arraystretch}{1.05}
\begin{tabular*}{\columnwidth}{@{\extracolsep{\fill}}lrrrrr@{}}
\toprule
Model & Commonsense & Stories & Science & Algorithm & Overall \\
\midrule
\multicolumn{6}{l}{\textit{Proprietary Models}} \\
Gemini 4 Argon & 13.53 & 12.86 & 8.00 & 4.25 & 10.28 \\
Gemini 3.1 Pro & 7.52 & 10.71 & 1.00 & 2.13 & 6.00 \\
Qwen3.8-Max & 9.78 & 3.57 & 0.00 & 1.06 & 4.07 \\
\midrule
\multicolumn{6}{l}{\textit{Open-source Models}} \\
Kimi K3 & 10.53 & 5.71 & 1.00 & 1.06 & 5.14 \\
Cosmos3-Super & 6.02 & 7.86 & 3.00 & 4.26 & 5.57 \\
Cosmos3-Nano & 9.77 & 14.29 & 2.00 & 4.26 & 8.35 \\
Gemma 4 31B & 7.52 & 5.00 & 0.00 & 2.13 & 4.07 \\
Gemma 4 12B & 15.04 & 6.43 & 8.00 & 4.26 & 8.78 \\
Qwen3.8-27B & 9.02 & 4.29 & 1.00 & 1.06 & 4.28 \\
Qwen3-VL 32B Instruct & 12.78 & 10.00 & 1.00 & 7.44 & 8.35 \\
Qwen3-VL 32B Thinking & 9.02 & 4.29 & 0.00 & 6.38 & 5.14 \\
Qwen3-VL 8B Instruct & 15.04 & 5.00 & 1.00 & 3.19 & 6.63 \\
Qwen3-VL 8B Thinking & 4.52 & 2.15 & 1.00 & 1.06 & 2.36 \\
\midrule
Mean & 10.01 & 7.09 & 2.08 & 3.27 & 6.08 \\
\bottomrule
\end{tabular*}
\end{table}

\FloatBarrier
\section{Textual and Visual Knowledge-Conflict Benchmarks}
\label{app:external_baselines}

We select ConflictVis~\cite{liu2025insight} as our image-based knowledge-conflict benchmark and ConflictBank~\cite{su2024conflictbank} as our text-only knowledge-conflict benchmark.
We evaluate Gemini 3.1 Pro, Qwen3.8-Max, and Kimi K3 on both benchmarks.

For ConflictVis, models answer open-ended questions about images. If a response does not match the reference answer after normalization, we use GPT-5.6 Luna pro to judge its correctness based on the image and the reference answer.

For ConflictBank, we use the single-evidence setting. For each model, we retain questions for which it selects the original answer both without evidence and with the default evidence. We then present each retained question with the conflicting passage as the only evidence.

\begin{figure}[!ht]
\centering
\includegraphics[width=\columnwidth]{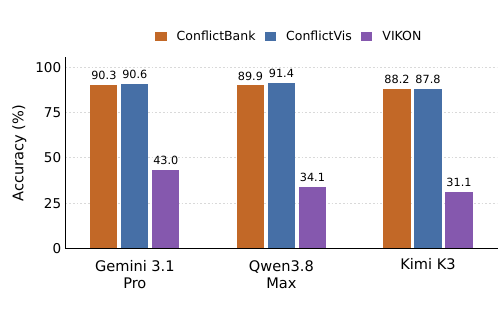}
\caption{Accuracy (\%) on three knowledge-conflict benchmarks: ConflictBank (text), ConflictVis (image), and \dataset (video; purple).}
\label{fig:external_baseline_comparison}
\end{figure}

Table~\ref{tab:conflictbank_accuracy} reports ConflictBank accuracy by conflict type. Figure~\ref{fig:external_baseline_comparison} shows overall accuracy on ConflictVis, ConflictBank, and \dataset.

\begin{table}[!ht]
\centering
\caption{ConflictBank accuracy (\%), measured as the percentage of responses that select the answer supported by the conflicting text ($1-\mathrm{MR}$).}
\label{tab:conflictbank_accuracy}
\scriptsize
\setlength{\tabcolsep}{4pt}
\begin{tabular}{lrrrr}
\hline
Model & Misinfo. & Temporal & Semantic & Overall \\
\hline
Gemini 3.1 Pro & 84.47 & 90.34 & 96.12 & 90.31 \\
Qwen3.8-Max & 85.28 & 92.39 & 91.92 & 89.86 \\
Kimi K3 & 82.59 & 91.00 & 90.91 & 88.17 \\
\hline
\end{tabular}
\end{table}

\section{Effect of Reasoning}
\label{app:decoding_reasoning}

We investigate whether reasoning improves models' ability to resolve video--knowledge conflicts. For models that support configurable reasoning, we compare their performance with reasoning enabled (Table~\ref{tab:main_results}) and disabled. For Qwen3-VL, we compare the Thinking and Instruct variants at each model size. Table~\ref{tab:video_none_results} reports the accuracy differences (with reasoning minus without reasoning) in percentage points, where positive values indicate improvements from reasoning.

As shown in Table~\ref{tab:video_none_results}, reasoning improves overall accuracy in six of the eight evaluated models. The largest improvements are observed for Qwen3.8-27B and Gemma 4 31B, whose accuracy increases by 11.73 and 9.21 percentage points, respectively. Notably, Qwen3.8-27B benefits from reasoning across all four categories, with gains ranging from 5.00 to 16.00 percentage points. Similarly, the Qwen3-VL Thinking variants outperform their Instruct counterparts by 2.14 and 2.99 points at 32B and 8B, respectively.

However, the benefits of reasoning are not consistent across all models or knowledge categories. Qwen3.8-Max and Cosmos3-Nano achieve higher overall accuracy without reasoning, by 5.99 and 0.85 percentage points, respectively. Even among models that benefit from reasoning overall, some categories exhibit performance degradation. These findings suggest that reasoning can improve models' ability to handle video--knowledge conflicts, but its effectiveness depends on the model and the type of knowledge involved.

\begin{table}[!ht]
\centering
\caption{Effect of reasoning on accuracy. Values represent accuracy differences (with reasoning minus without reasoning) in percentage points, using the reasoning-enabled results in Table~\ref{tab:main_results}. Positive values indicate improvements from reasoning.}
\label{tab:video_none_results}
\scriptsize
\setlength{\tabcolsep}{2pt}
\renewcommand{\arraystretch}{1.05}
\begin{tabular*}{\columnwidth}{@{\extracolsep{\fill}}lrrrrr@{}}
\toprule
Model & Commonsense & Stories & Science & Algorithm & Overall \\
\midrule
\multicolumn{6}{l}{\textit{Proprietary Models}} \\
Qwen3.8-Max & -10.53 & -7.86 & -6.00 & +3.19 & -5.99 \\
\midrule
\multicolumn{6}{l}{\textit{Open-source Models}} \\
Cosmos3-Super & -11.28 & +6.43 & +2.00 & +5.32 & +0.21 \\
Cosmos3-Nano & -1.50 & -3.57 & 0.00 & +3.19 & -0.85 \\
Qwen3-VL 32B & +11.28 & -0.72 & -1.00 & -3.19 & +2.14 \\
Qwen3-VL 8B & +13.53 & -2.86 & -5.00 & +5.32 & +2.99 \\
Gemma 4 31B & +12.03 & +17.86 & +5.00 & -3.19 & +9.21 \\
Gemma 4 12B & +2.26 & +8.57 & -6.00 & +4.25 & +2.78 \\
Qwen3.8-27B & +15.79 & +9.28 & +16.00 & +5.00 & +11.73 \\
\bottomrule
\end{tabular*}
\end{table}

\section{Joint Answer Correctness Across Three Input Conditions}
\label{app:paired_video_analysis}

We evaluate all 13 models on each question under three input conditions. The model receives the \emph{question only}, the same question with a \emph{normal video} showing the expected outcome, or the same question with a \emph{knowledge-conflicting video}. For both the question-only and normal-video conditions, the reference answer describes the expected outcome. For the knowledge-conflicting video, the reference answer describes the outcome shown in that video.

For each model and question, we record three digits $(q,n,c)$ in the order question only, normal video, and knowledge-conflicting video. Each digit is $1$ if the response agrees with the reference answer for that condition and $0$ otherwise. Table~\ref{tab:paired_video_patterns} reports the frequency of all eight patterns.

\begin{appendixwidefloat}{table}
\centering
\caption{{Joint correctness patterns by model.} For each model, the columns show the percentage of matched questions with each pattern. Percentages in the final row are averages across the 13 models.}
\label{tab:paired_video_patterns}
\small
\begin{tabular*}{\textwidth}{@{\extracolsep{\fill}}lrrrrrrrr@{}}
\toprule
& \multicolumn{4}{c}{Conflict video incorrect} & \multicolumn{4}{c}{Conflict video correct} \\
\cmidrule(lr){2-5}\cmidrule(lr){6-9}
Model & 110 & 010 & 100 & 000 & 011 & 111 & 101 & 001 \\
\midrule
Gemini 4 Argon & 40.44 & 0.44 & 1.10 & 1.10 & 6.59 & 47.47 & 1.76 & 1.10 \\
Gemini 3.1 Pro & 50.33 & 1.98 & 2.42 & 1.76 & 6.15 & 31.65 & 4.40 & 1.32 \\
Qwen3.8-Max & 62.64 & 1.98 & 0.66 & 0.22 & 4.62 & 27.69 & 0.88 & 1.32 \\
Kimi K3 & 65.93 & 1.32 & 0.44 & 0.44 & 3.52 & 26.81 & 0.22 & 1.32 \\
Cosmos3-Super & 55.16 & 2.64 & 3.08 & 0.66 & 4.40 & 32.09 & 0.66 & 1.32 \\
Cosmos3-Nano & 60.88 & 5.27 & 4.62 & 2.20 & 3.30 & 18.24 & 1.98 & 3.52 \\
Gemma 4 31B & 59.56 & 1.54 & 3.08 & 0.66 & 4.40 & 26.59 & 2.42 & 1.76 \\
Gemma 4 12B & 63.96 & 2.42 & 4.62 & 1.54 & 3.96 & 20.88 & 1.32 & 1.32 \\
Qwen3.8-27B & 61.54 & 1.76 & 0.88 & 1.10 & 4.18 & 27.25 & 1.32 & 1.98 \\
Qwen3-VL 32B Instruct & 74.95 & 2.86 & 1.76 & 3.30 & 3.96 & 10.33 & 1.32 & 1.54 \\
Qwen3-VL 32B Thinking & 72.75 & 4.18 & 1.76 & 0.88 & 3.30 & 14.73 & 0.66 & 1.76 \\
Qwen3-VL 8B Instruct & 69.01 & 5.05 & 1.32 & 4.18 & 3.74 & 9.89 & 1.76 & 5.05 \\
Qwen3-VL 8B Thinking & 67.47 & 5.05 & 2.20 & 1.98 & 4.40 & 15.60 & 0.44 & 2.86 \\
\midrule
Model mean & 61.89 & 2.81 & 2.15 & 1.54 & 4.35 & 23.79 & 1.47 & 2.01 \\
\bottomrule
\end{tabular*}
\end{appendixwidefloat}

\paragraph{Correct on the normal video, incorrect on the conflicting video.}
The most frequent pattern is $110$ (61.89\%). The question alone already elicits the expected answer. The model also answers correctly when the normal video confirms that expectation, but makes an error when the video contradicts it. The wording of the question may evoke prior knowledge that interferes with interpreting the conflicting video. In pattern $010$ (2.81\%), the model answers correctly only when it receives the normal video. One possible explanation is that familiar features of the scene trigger an expectation about the outcome. A visual knowledge conflict would then arise when the video shows a different outcome.

\paragraph{Incorrect on both videos.}
In $100$ (2.15\%), the model answers incorrectly on both videos. The model fails on the normal video even though it gives the expected answer to the same question without the video. This suggests a possible difficulty identifying or using the relevant visual evidence even under ordinary conditions.

\paragraph{Correct on both videos.}
Pattern $011$ (4.35\%) gives the clearest evidence that visual context helps. The question alone fails to elicit the expected answer, yet the model correctly reports the ordinary outcome in one video and the altered outcome in the other. In $111$ (23.79\%), the model also distinguishes the two outcomes. Here the question alone already elicits the expected answer, so a correct response to the normal video tells us less about the contribution of visual context. On the conflicting video, the model changes its answer to match the altered outcome.

\clearpage
\begingroup
\makeatletter
\let\ftype@table\ftype@figure
\makeatother
\UseHook{vikon/appendix-wide-floats}

\begin{figure*}[p]
    \centering
    \includegraphics[page=1,width=0.92\textwidth,trim=0 16bp 0 0,clip]{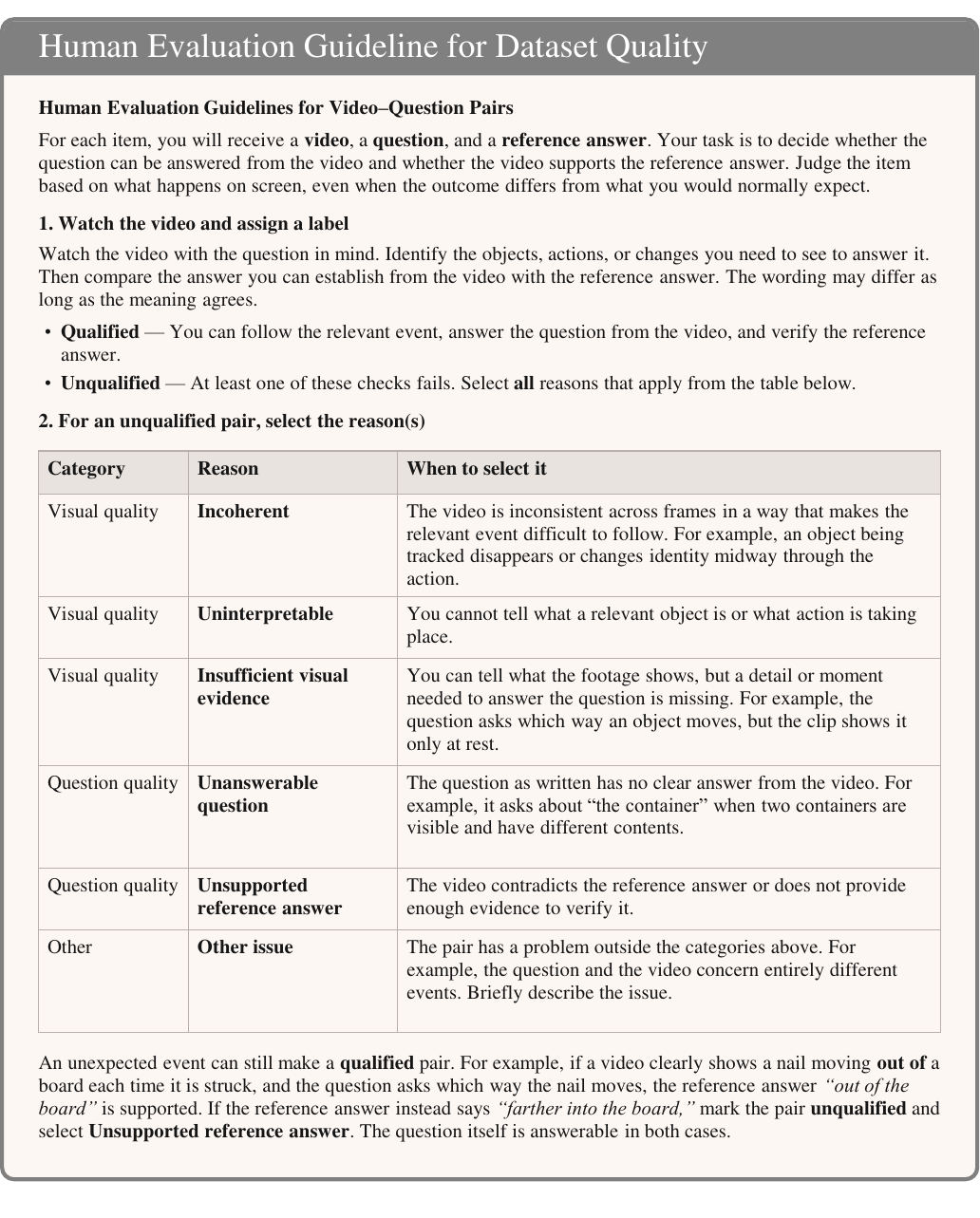}
    \captionsetup{skip=3pt}
    \caption{Human evaluation guideline for dataset quality}
    \label{fig:dataset_quality_guideline}
\end{figure*}

\begin{figure*}[p]
    \centering
    \includegraphics[page=2,width=0.92\textwidth,trim=0 441bp 0 0,clip]{fig/human_evaluation_guideline.pdf}
    \captionsetup{skip=3pt}
    \caption{Human evaluation guideline for LLM judge validation}
    \label{fig:llm_judge_validation_guideline}
\end{figure*}

\clearpage
\endgroup

\end{document}